\documentclass[11pt]{article}

\usepackage{acl}
\usepackage{kotex}

\usepackage{times}
\usepackage{latexsym}
\usepackage[T1]{fontenc}
\usepackage[utf8]{inputenc}
\usepackage{microtype}
\usepackage{inconsolata}
\usepackage{graphicx}
\usepackage{titlesec} 
\usepackage{caption}  
\usepackage{amsmath}

\newcommand\blfootnote[1]{%
  \begingroup
  \renewcommand\thefootnote{}\footnote{#1}%
  \addtocounter{footnote}{-1}%
  \endgroup
}
\title{BenchPress: Evaluation Planning with Cognitive-Ability Tags Aligned to LLM Benchmark Score Patterns}

\author{
  \textbf{Giyoon Jang}$^{*}$ \quad
  \textbf{Seonghyeon Cho}$^{*}$ \quad
  \textbf{Doyun Kim}\quad
  \textbf{Minsoo Song} \\
  \textbf{Jihun Song} \quad
  \textbf{Kyojun Choo} \quad
  \textbf{Chailin Nam} \quad
  \textbf{Chanjun Park}$^{\dagger}$ \\
  Soongsil University \\
  \texttt{\{jyjang1130, chosh040, doyunkim, ecoses042,}\\ 
  \texttt{songjh2125, kjun5644, skacofls26\}@soongsil.ac.kr} \\
  \texttt{chanjun.park@ssu.ac.kr} 
}

\begin{document}
\maketitle

\blfootnote{$^\dagger$ Corresponding Author}
\blfootnote{$^{*}$These authors contributed equally}

\begin{abstract}\label{sec:abs}
As the ecosystem for evaluating Large Language Models (LLMs) expands, selecting the right benchmarks has become a decision-making bottleneck. While existing leaderboards and frameworks partially alleviate this, they do not directly support constructing evaluation sets tailored to specific user objectives or interpreting the subsequent results. This leaves model evaluation reliant on post-hoc, benchmark-centric choices, significantly increasing the burden of evaluation design. In this paper, we propose \textsc{BenchPress}\footnote{\url{https://ssu-nlp.github.io/BenchPress/}} \footnote{\url{https://github.com/SSU-NLP/BenchPress}}, a system that generates and refines benchmark classification criteria through an LLM-driven, closed-loop cognitive-ability tagging pipeline. \textsc{BenchPress} structures diverse benchmarks into a cognitive-ability-centric taxonomy. When a user selects a target ability, the system automatically constructs a customized evaluation dataset. By providing associated model references and quantitative scoring criteria, \textsc{BenchPress} enables a seamless workflow from dataset construction to result interpretation. Our ability-based tags effectively classify existing benchmarks, and the accompanying web interface allows users to efficiently explore customized benchmark sets and reference scores matching their specific evaluation goals. A demo video is available at \url{https://youtu.be/zF_kGEbVKsI}.
\end{abstract}

\section{Introduction}\label{sec:introduction}
As the applications of Large Language Models (LLMs) expand across diverse fields, the evaluation ecosystem designed to precisely measure their abilities has experienced explosive growth~\cite{Guo2023EvaluatingLL, chang2024survey}. New benchmarks targeting specific tasks, domains, and reasoning abilities are constantly being introduced~\cite{phan2025humanity, xuan2025mmlu, miserendino2025swe}, serving as essential tools for identifying the strengths and limitations of various models~\cite{liang2022holistic}. Paradoxically, however, this flood of benchmarks has created a severe \textit{decision-making bottleneck} for researchers and practitioners: \textit{exactly which benchmarks should be selected?}\cite{ni2025surveylargelanguagemodel}

Existing leaderboards and integrated evaluation frameworks have significantly contributed to aggregating fragmented evaluation results and enabling post-hoc comparisons among models~\cite{kim2025open}. Yet, they fail to address the fundamental challenge encountered at the very beginning of the evaluation design phase~\cite{dehghani2021benchmark}: \textit{Which combination of benchmarks should I construct to measure a specific target ability?} Consequently, evaluators are often forced to rely on conventional, popularity-driven benchmark selections or bear the heavy burden of interpreting what the evaluation results actually signify in terms of underlying abilities.
\begin{figure*}[t]
    \centering
    \includegraphics[width=0.98\textwidth]{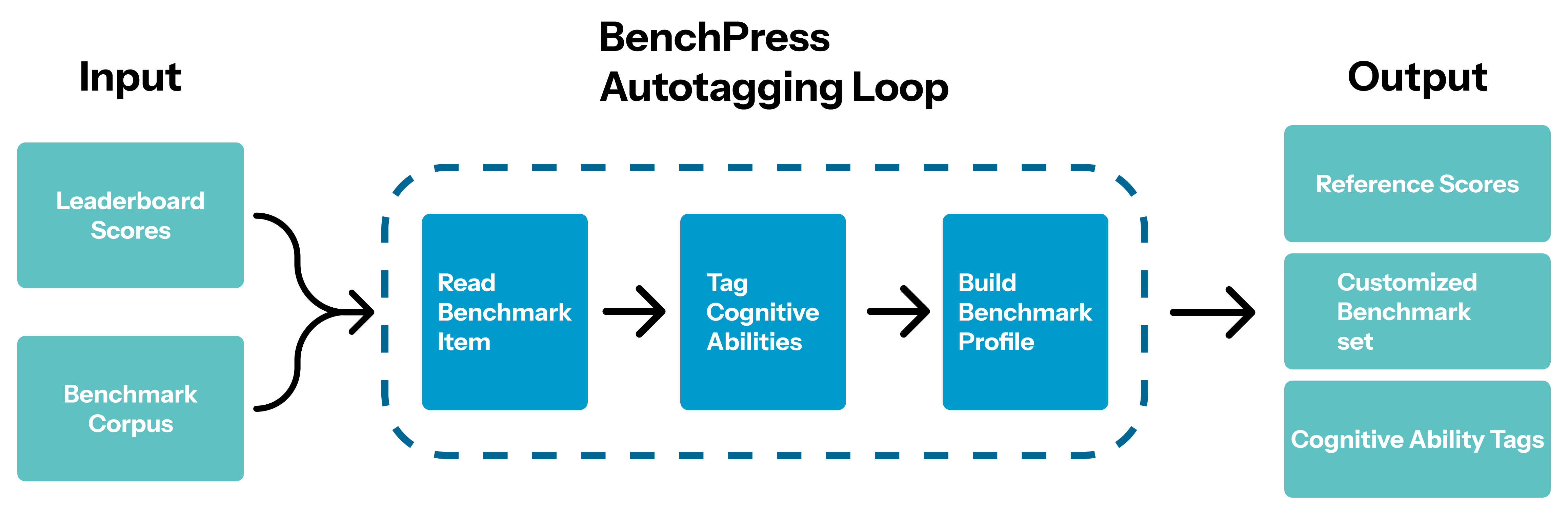}
    \caption{Overview of the \textsc{BenchPress} pipeline. From a raw benchmark corpus and historical leaderboard scores, the Autotagging Loop reads each benchmark item, tags its required cognitive abilities, and aggregates them into a per-benchmark profile, aligning these with empirical model-performance patterns. For a user-selected target ability, the taxonomy then yields three outputs: cognitive ability tags that characterize each benchmark, a customized compact benchmark set, and neighbor benchmarks whose reference scores anchor result interpretation.}
    \label{fig:system-overview}
\end{figure*}
We argue that a key cause of this bottleneck lies in the "surface-level domain labels" that currently dominate the classification scheme of the benchmark ecosystem. Labels such as \textit{math}, \textit{coding}, or \textit{knowledge} only describe the outward appearance of the tasks; they do not represent the underlying \textit{cognitive abilities} required to solve them. 
For instance, evaluating LLMs for scientific applications may require assessing both \textit{external knowledge retrieval} and \textit{formal deduction}. However, domain labels alone do not allow evaluators to directly compare the extent to which different benchmarks require each of these abilities.

Our analysis shows that GPQA~\cite{rein2023gpqagraduatelevelgoogleproofqa} and SimpleQA~\cite{wei2024measuring}—despite both being categorized under the "knowledge" domain—require completely different abilities (multi-step scientific reasoning vs. simple fact recall) and exhibit near-zero correlation in model performance rankings. 

Conversely, GPQA and SciCode~\cite{tian2024scicode}, which belong to entirely different domains, share a common requirement for "scientific reasoning," resulting in highly correlated performance rankings. This discrepancy clearly demonstrates that the existing domain-centric taxonomy is an insufficient criterion for exploring and constructing evaluation sets aligned with specific evaluation goals.

To relieve these limitations, we propose \textbf{\textsc{BenchPress}}, an evaluation planning system that restructures benchmarks based on \textit{required cognitive abilities} rather than surface domains, thereby supporting user-centric benchmark exploration and customized evaluation set construction. \textsc{BenchPress} is powered by the \textit{Autotagging Loop}, a closed-loop pipeline that maps benchmark items to fixed abilities and refines them autonomously, without requiring human ground-truth labels. When a user selects a target ability, \textsc{BenchPress} recommends matching benchmarks aligned with the selected ability and provides historical model scores of tag-based "neighbor" benchmarks to serve as robust reference points for interpretation. Empirical analysis shows that the ability-tag similarity of \textsc{BenchPress} shows stronger alignment with model-ranking agreement than coarse domain labels and outperforms domain-based and random neighbor selection at the same neighbor budget in our experiments.

\section{Related Work}\label{sec:relatedwork}
\paragraph{Benchmark Execution and Model Comparison} 
Frameworks such as \textit{lm-evaluation-harness}~\cite{eval-harness,biderman2024lessons} and HELM~\cite{liang2022holistic} standardize data loading, prompting, and metrics, while leaderboards~\cite{chiang2024chatbot, open-llm-leaderboard-v2, kim2025open} centralize model comparison. These systems cover the \textit{downstream} phases of evaluation — execution and reporting — and presuppose that the evaluator already knows which benchmarks to run.

\paragraph{Organizing the Benchmark Ecosystem}
Survey studies~\cite{chang2024survey, Guo2023EvaluatingLL, ni2025surveylargelanguagemodel} categorize the exploding benchmark space by task, domain, and methodology. These taxonomies, however, inherit the surface-level domain labels (\textit{math}, \textit{coding}, \textit{knowledge}) that describe what a benchmark is \textit{about}, not which abilities its items \textit{require} — and remain static, descriptive references rather than tools for constructing evaluations.

\paragraph{Score-Pattern Analysis of Benchmarks}
A complementary line analyzes benchmarks through empirical model-score patterns: the arbitrariness of benchmark choice~\cite{dehghani2021benchmark} and post-hoc diagnosis of what abilities a benchmark measures~\cite{kim2025benchmarkprofilingmechanisticdiagnosis}. These works \textit{diagnose} the structure hidden in score patterns, but stop short of turning it into an interpretable, queryable representation that supports building new evaluation sets.
\begin{figure*}[t]
    \centering
    \includegraphics[width=0.98\textwidth]{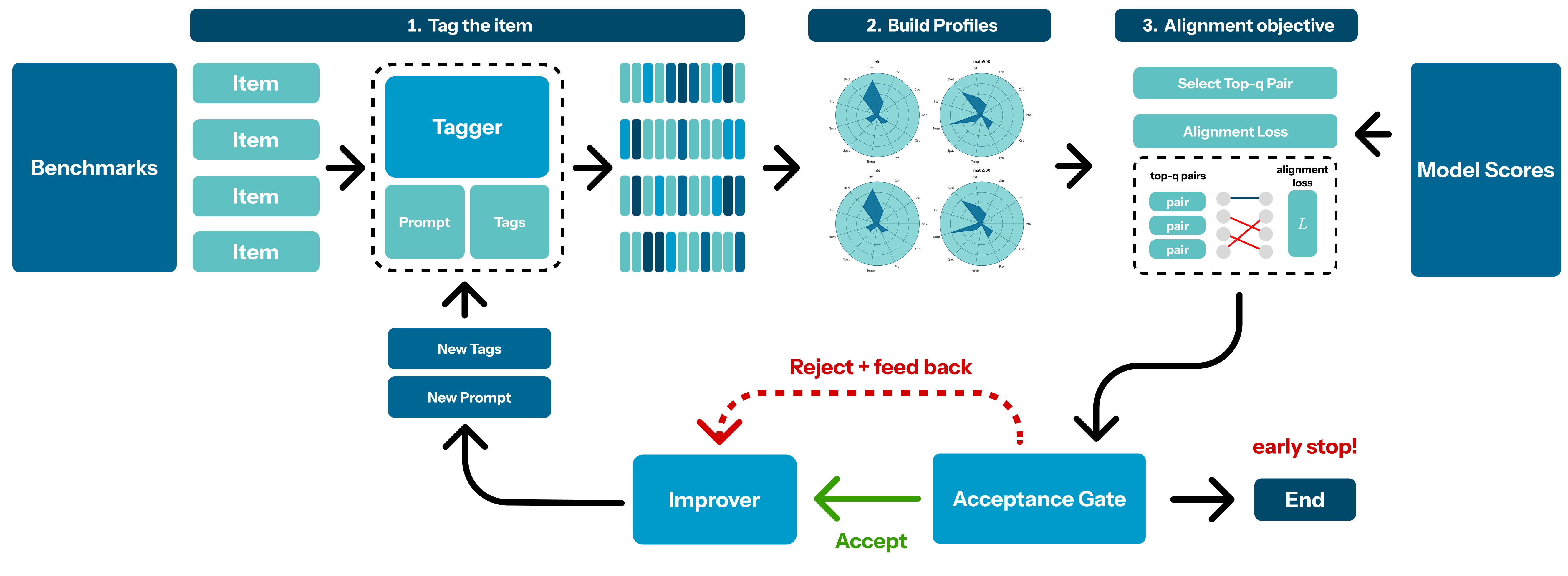}
    \caption{System architecture of the Autotagging Loop. The pipeline iteratively performs item-level multi-axis tagging, benchmark profile aggregation, alignment loss computation, and prompt/tag refinement.}
    \label{fig:loop-overview}
\end{figure*}
\textsc{BenchPress} closes these gaps jointly: it replaces domain labels with cognitive-ability tags, refines them against empirical score patterns via a closed-loop pipeline without human labels, and operationalizes the result into an end-to-end evaluation planning workflow.

\section{BenchPress}\label{sec:3}
\textsc{BenchPress} is an evaluation planning system that translates a user's evaluation intent into ability requirements, matching them with a benchmark combination matched to the user's target abilities and reference scores. As illustrated in Figure~\ref{fig:system-overview}, it structures benchmarks via cognitive ability tags rather than surface domains, enabling dynamic and customized evaluation design.

\subsection{Key Features}\label{sec:3.1}
\paragraph{Ability-Driven Benchmark Exploration}
When a user selects a target ability tag or adjusts the relative weights of abilities via an interactive radar chart, \textsc{BenchPress} recommends benchmarks whose ability profiles match these criteria. Because benchmarks are queried by underlying cognitive requirements rather than surface domains, users can distinguish and select those that truly fit their evaluation goals, even within the same conventional domain.

\paragraph{Benchmark Profile and Recommendation Rationale}
The system presents the specific abilities measured by each benchmark as tags and quantitative profiles, and explains why each benchmark was recommended by linking it to the user's selected ability criteria. This transparency lets users review the intensity of each required ability and fine-tune their dataset composition rather than blindly accepting black-box recommendations.

\paragraph{Customized Evaluation Set Construction and Sharing}
The selected benchmarks are compiled into a single evaluation dataset based on the user-specified number of samples per benchmark. The resulting configuration is published as a manifest (recipe) that records the fixed revisions and sampling seeds for each data source, without redistributing the raw data. Anyone can thus reproduce the exact evaluation set and load it directly from the Hugging Face Hub for their own pipelines.

\subsection{Autotagging Loop}\label{sec:3.2}
Figure~\ref{fig:loop-overview} illustrates the \textit{Autotagging Loop}, which optimizes ability tags by iteratively classifying items, aggregating benchmark profiles, computing alignment loss, and revising tag guidelines based on empirical performance patterns.

\paragraph{Ability Tagger}
To determine ability requirements based solely on item text, we treat a predefined set of tags $V=\{a_1,\dots,a_K\}$. For each item $x \in X_b$ in benchmark $b$, the tagger assigns a five-level ordinal relevance label $L:\{\textit{absent}, \textit{weak}, \textit{medium}, \textit{strong}, \textit{dominant}\}$.

The tagging function $T: X \times V \rightarrow L$ casts this as an item-level multi-ability ordinal classification problem, generating a relevance vector $\big(T(x,a_1),\dots, T(x,a_K)\big)$ without relying on external metadata (details in Appendix~\ref{sec:appendix-tagger}).

\paragraph{Benchmark Profile Aggregation}
We map the ordinal labels $L$ into numerical scores $\ell: L \rightarrow \{0, 0.25, 0.5, 0.75, 1\}$. The ability profile $p_b$ for benchmark $b$ is the average relevance score across validly tagged items $X_b^{\mathrm{valid}}$:
\begin{equation}
\label{eq:profile}
    p_b[k] = \frac{1}{|X_b^{\mathrm{valid}}|}\sum_{x \in X_b^{\mathrm{valid}}} \ell(T(x, a_k))
\end{equation}
The tag similarity between benchmarks is measured as the cosine similarity of their profiles, $s(b,b') = \cos(p_b, p_{b'})$.

\paragraph{Alignment Loss}
We assume benchmarks with similar ability profiles should exhibit similar model performance rankings. For a benchmark pair $(b,b')$, the target similarity $\rho(b,b')$ is the Spearman rank correlation of their shared models' scores. Selecting the top $q$ proportion of pairs $P_q$ (e.g., $q=20\%$) based on tag similarity $s(b,b')$, we compute the average rank correlation score:
\begin{equation}
\label{eq:score}
    \mathrm{score} = \frac{1}{|P_q|}\sum_{(b,b') \in P_q}\rho(b,b')
\end{equation}
The final alignment loss $\mathcal{L}$ is defined by linearly transforming this score for minimization:
\begin{equation}
\label{eq:loss}
    \mathcal{L} = 1 - \frac{\mathrm{score}+1}{2}
\end{equation}

\paragraph{Feedback-based Improver}
An \textit{improver} LLM proposes a revised tagging prompt each round. It may rewrite the tagging instructions and edit the ability vocabulary by merging, splitting, adding, or removing axes, guided by the top-ranked positive pairs whose tag similarity and model-rank similarity disagree. To keep the axes grounded in cognitive operations, it may not reference model names, leaderboard scores, or difficulty cues. A revision is admitted only through an \textit{acceptance gate} that keeps a change only when it lowers the alignment loss $\mathcal{L}$ with statistical confidence, and the loop stops early once revisions no longer pass, aiming to reduce sensitivity to item-sampling noise. The bootstrap procedure, confidence threshold, and early-stopping rule are given in Appendix~\ref{sec:appendix-refine}.

\subsection{BenchPress Tour}\label{sec:3.3}
\begin{figure}[t]
    \centering
    \includegraphics[width=0.9\linewidth]{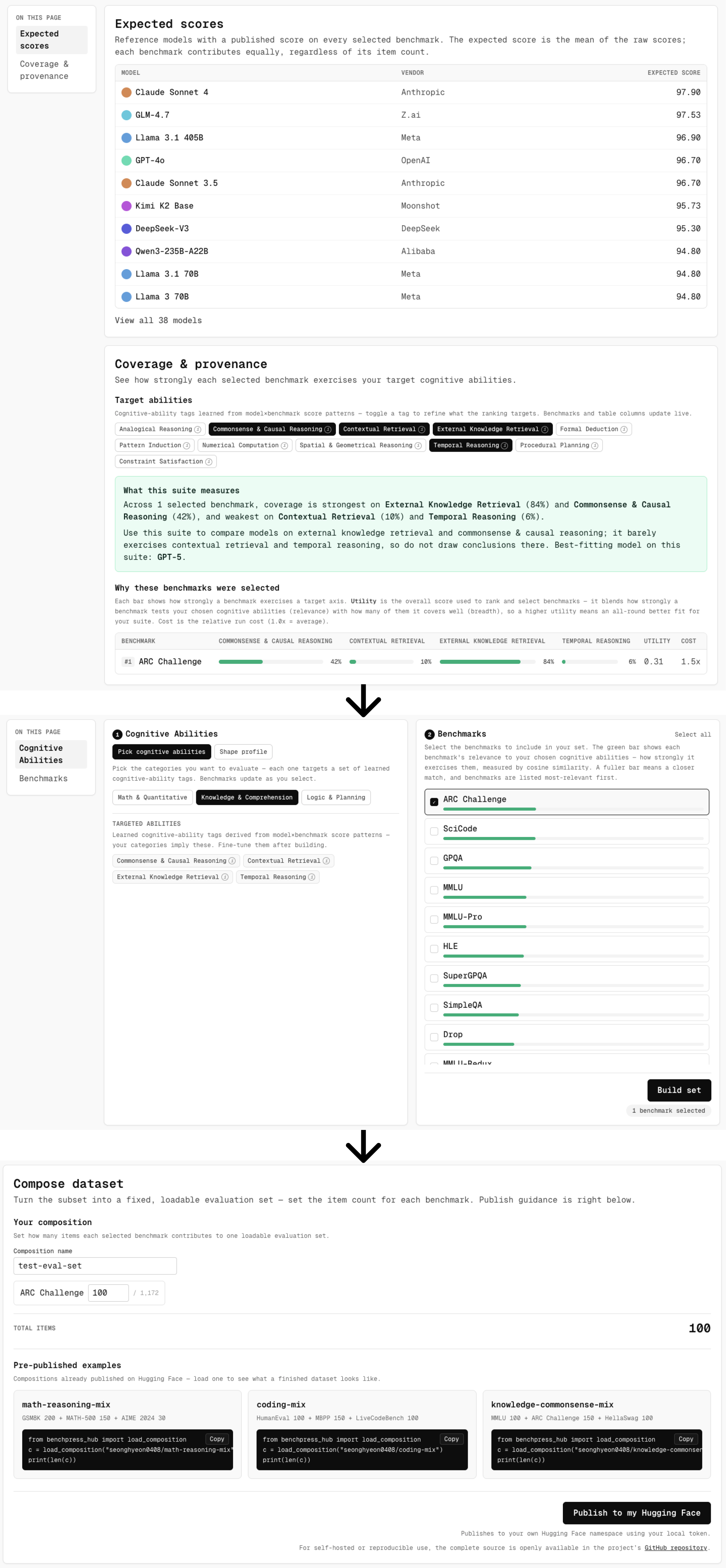}
    \caption{BenchPress Builder page} 
    \label{fig:benchpress_tour}
\end{figure}

\textsc{BenchPress} provides a seamless, five-step workflow—spanning from ability intent to benchmark selection, dataset construction, and reference score interpretation as shown in Figure~\ref{fig:benchpress_tour}.

\textbf{(1) Ability Selection} Users begin by defining their evaluation objective rather than searching for a benchmark name. They can select specific ability tags (e.g., Numerical Computation or Pattern Induction) or manually adjust their target profile using a radar chart.

\textbf{(2) Benchmark Composition} Users can construct their composition by inspecting each benchmark's ability profile and its expected reference model rankings. Benchmarks are ranked by a utility score combining relevance and coverage breadth. The interface also displays illustrative relative execution costs to support budget-aware benchmark selection.

\textbf{(3) Evaluation Set Construction} The finalized combination is published as a manifest specifying the number of items per benchmark, with a user-adjustable default of 100 items or all available items for benchmarks with fewer than 100 items. It can be loaded directly from the Hugging Face Hub and used for evaluation without needing to redistribute raw source data.

\textbf{(4) Reference Score Comparison} The system provides historical model scores for each selected benchmark. Users can seamlessly compare their own model's results against these established baselines and verify the sources.

\textbf{(5) Export Configuration} The comprehensive evaluation setup—including the benchmark list, item composition, reference scores, and loading parameters—can be exported for immediate reuse in experimental codebases or automated evaluation pipelines.

\section{Experiments}\label{sec:4}
This section validates each component of the \textsc{BenchPress} design in stages. We first examine whether ability tags validly characterize benchmarks—that is, whether they capture inter-benchmark relationships better than surface domain labels (\S\ref{sec:4.2}). We then verify whether the scores of tag-similar neighbor benchmarks serve as valid reference points for interpretation (\S\ref{sec:4.3}). Finally, we use a user study to test whether these features improve the actual benchmark selection process (\S\ref{sec:4.4}).

\subsection{Experimental setup}\label{sec:4.1}
\paragraph{Datasets and models}
We compile per-benchmark model scores from public leaderboards and technical reports, retaining only benchmarks with stable shared-model coverage, which yields a score matrix of 13 models and 19 benchmarks. The benchmarks span three families—math reasoning, coding, and knowledge/reasoning; the full lists of benchmarks and models are given in Appendix~\ref{sec:appendix-benchmarks} and Appendix~\ref{sec:appendix-models}, respectively. While our experiments use this fixed matrix, the deployed interface draws on a broader collection of public reference scores and displays models with reported scores on all
user-selected benchmarks.

\paragraph{User study}
We designed a user study around the product's core need: a practitioner who must select evaluation benchmarks but does not know which are appropriate and wants a compact suite. The task follows the intended flow of defining a target ability in the Builder, accepting the recommended benchmarks, selecting a compact subset, and inspecting the coverage and model-shortlist explanations. To assess user preference for the taxonomy itself, we contrast two conditions under the same workflow: an ability-tag condition that organizes benchmarks by cognitive abilities, and a domain condition that organizes them by application area as in current practice. Each participant completes five scenarios, each fixing one application area but requiring the evaluation of several distinct abilities.

\subsection{Are Ability–Benchmark Mappings Valid?}\label{sec:4.2}
\paragraph{Tagger selection}
The reliability of tagging results depends on the tagger model. Using the tags of large teacher models as reference, we measure each candidate small model's fidelity (cosine similarity of benchmark profiles) and per-item cost, and select the lowest-cost model that passes the fidelity gate. Because a single-teacher reference favors candidates from the same model family, we adopt consensus fidelity against four teachers from different families as the selection criterion. Qwen3.5-27B~\footnote{\url{https://qwen.ai/blog?id=qwen3.5}} was the only candidate to pass, and all subsequent tagging uses this tagger with reasoning disabled. Details of the selection procedure and per-candidate results are given in Appendix~\ref{sec:appendix-tagger}.

\begin{figure}[t]
    \centering
    \includegraphics[width=\linewidth]{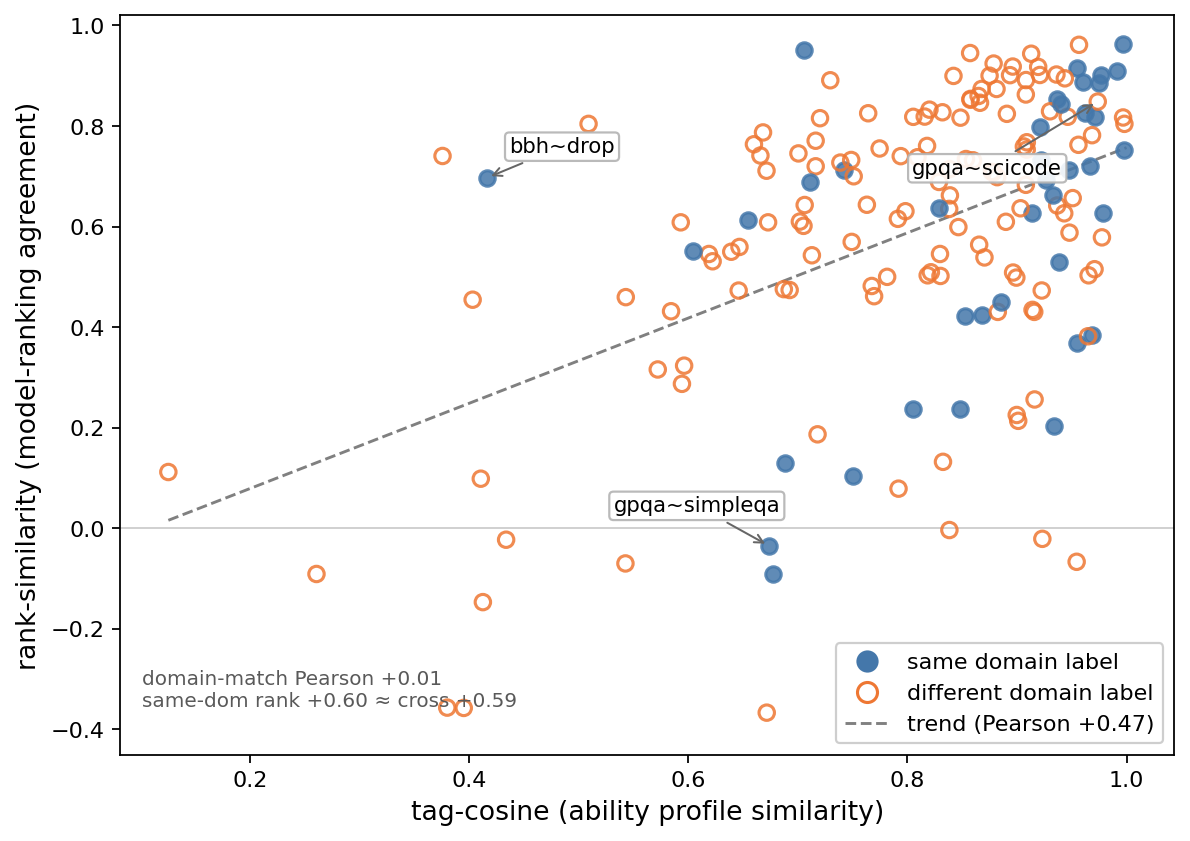}
    \caption{Tag validity. Each point is a benchmark pair. The $x$-axis is tag-profile cosine similarity, and the $y$-axis is model-ranking Spearman correlation. Tag similarity is associated with ranking agreement (Pearson $0.41$, $0.45$ after controlling for domain), whereas domain level exhibits negligible correlation (Pearson $0.01$, same-domain pairs average $\rho=0.595$ vs.\ cross-domain $0.589$). Labeled cases: GPQA--SimpleQA (same domain, far tags $s=0.701$, $\rho=-0.04$) and GPQA--SciCode (cross domain, near tags $s=0.932$, $\rho=0.85$).}
    \label{fig:tag-validity}
\end{figure}

\paragraph{Tag validity}
We validate whether ability tags characterize benchmarks appropriately by comparing them against surface domain labels. A final list of these ability tags is provided in Table~\ref{tab:appendix-tags}. We use the final 11-dimensional ability profiles obtained after refinement and compute model-ranking agreement over all available shared models (9--13 per benchmark pair). We additionally estimate 95\% confidence intervals by bootstrapping over models. Figure~\ref{fig:tag-validity} plots each benchmark pair as one point, relating tag-profile similarity to model-ranking correlation, and distinguishes same-domain pairs (filled) from cross-domain pairs (open). Higher tag similarity shows a clear tendency toward higher ranking correlation (Pearson $r=0.410$, 95\% CI $[0.15, 0.48]$), whereas the two kinds of points are intermixed—whether a pair shares a domain explains almost none of the ranking correlation ($r=0.010$). 

This contrast is especially stark in individual cases: GPQA and SimpleQA, both in the knowledge domain, demand scientific reasoning and factual recall respectively, so they differ sharply in tags and rankings alike, while GPQA and SciCode, from different domains, share scientific reasoning and are similar in both. Domain labels group the former wrongly and separate the latter wrongly; ability tags reflect both patterns. 

\paragraph{Generalization}
We further examine whether tag--performance alignment holds on items and benchmarks unseen during refinement. On a disjoint sample of items from 12 benchmarks, the Pearson correlation increased from 0.132 to 0.260 after refinement. Under five-fold cross-validation, we additionally evaluate pairs in which both benchmarks were held out during refinement.
Across 28 such pairs, the refined tags achieved a Pearson correlation of $0.297$, compared with $0.277$ for the initial profiles and $-0.063$ for domain labels. These results provide preliminary evidence of generalization, although the improvement over the initial profiles is modest. Detailed results are provided in Appendix~\ref{sec:appendix-refine}.

\subsection{Do Neighbor Reference Scores Provide an Interpretable Anchor?}\label{sec:4.3}
\paragraph{Reference scores}
For any given benchmark, \textsc{BenchPress} additionally presents model scores from its tag-similar neighbor benchmarks. These allow users to anticipate how models are likely to rank on that benchmark and to gauge where their own evaluated model stands.

We test whether these neighbor scores constitute a valid anchor by designating one benchmark as the target and predicting its model ranking solely from the scores of tag-similar neighbors among the remaining benchmarks, then comparing against the actual ranking. Specifically, we select the top-$k$ neighbors most similar to the target's tag profile, average their scores weighted by tag similarity to form a predicted ranking, and measure its Spearman correlation with the actual ranking.

\begin{figure}[t]
    \centering
    \includegraphics[width=\linewidth]{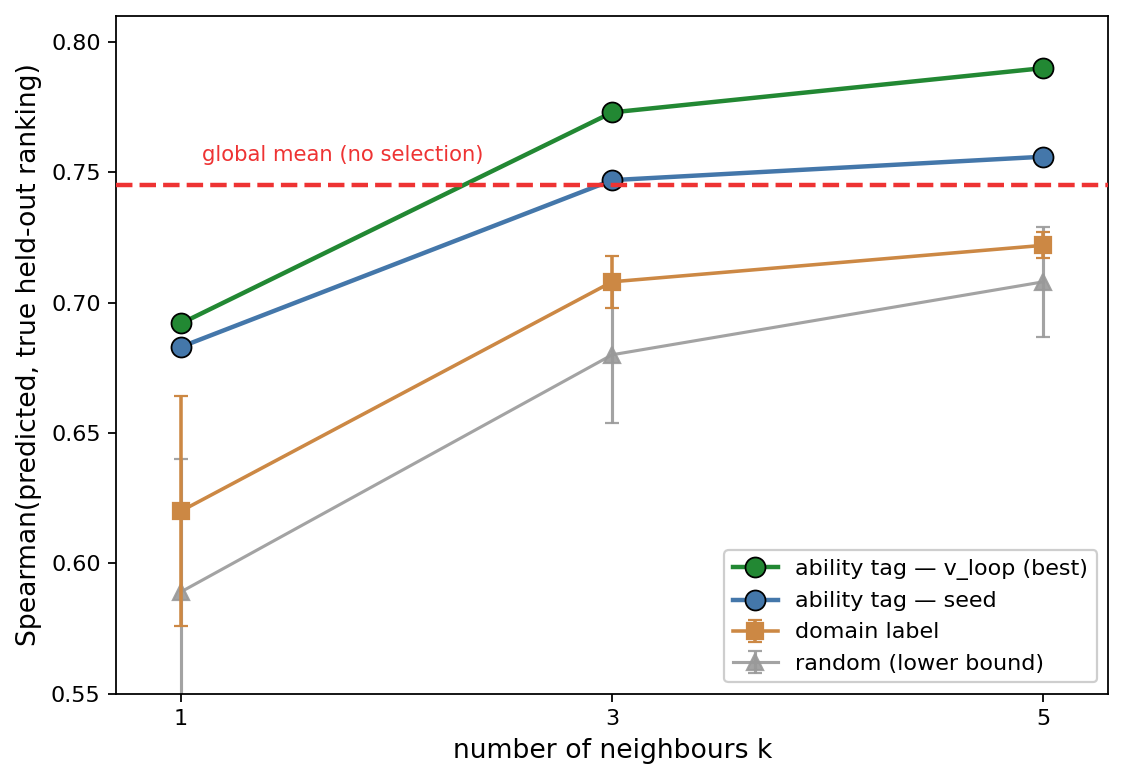}
    \caption{Rank prediction. Predicting a target benchmark's model ranking from the scores of its top-$k$ tag-neighbors, without evaluating that benchmark directly. At the same budget $k$, ability-tag selection beats domain-label and random selection.}
    \label{fig:surrogate}
\end{figure}

As shown in Figure~\ref{fig:surrogate}, at the same neighbor budget $k$, ability-tag-based selection consistently outperforms domain-label-based and random selection across all $k$. Using tags refined by the Autotagging Loop further improves prediction accuracy over the seed tags.

\paragraph{Baseline comparison}
The dashed line in Figure~\ref{fig:surrogate} is the global-mean baseline, which averages scores over all benchmarks without any neighbor selection. Because performance differences between models dominate regardless of the benchmark, this baseline is fairly strong ($\rho=0.745$); as a result, seed-tag selection surpasses it only marginally ($\rho=0.747$ at $k=3$ and $\rho=0.756$ at $k=5$) and only once enough neighbors are used. Refined tags, in contrast, exceed the global mean by 0.028 at $k=3$ ($\rho=0.773$) and 0.045 at
$k=5$ ($\rho=0.790$). In short, the core benefit of tag-based neighbor selection lies in its relative advantage over domain and random selection at the same budget, and refined tags additionally surpass even the selection-free global-mean baseline.

\subsection{Do Users Prefer Ability-Based Benchmark Selection?}\label{sec:4.4}
\begin{table}[t]
    \centering
    \small
    \setlength{\tabcolsep}{4pt}
    \begin{tabular}{lcccc}
        \hline
        \textbf{Scenario} & \textbf{Mean} & \textbf{SD} & \textbf{Pref.} & \textbf{$p$} \\
        \hline
        Long-context   & 4.20 & 0.42 & 10/10 & 0.002 \\
        Legal          & 4.10 & 1.20 & 8/10  & 0.031 \\
        Medical        & 3.10 & 1.52 & 4/10  & 0.750 \\
        Education      & 4.30 & 0.67 & 9/10  & 0.004 \\
        Software dev.  & 4.40 & 0.97 & 9/10  & 0.010 \\
        \hline
        \textbf{Pooled} & 4.02 & 1.10 & 40/50 & $<.01$ \\
        \hline
    \end{tabular}
    \caption{Scenario-based preference between the two schemes (1: domain preferred, 3: comparable, 5: ability-tag preferred). "Pref." counts responses rating the ability-tag scheme above the neutral midpoint. $p$-values are from a Wilcoxon signed-rank test against the neutral value.}
    \label{tab:userstudy-scenario}
\end{table}

We conducted a user study with 10 participants experienced in benchmark selection, including six graduate students, two researchers, one undergraduate student, and one industry practitioner. Each of the five scenarios gave participants a realistic evaluation goal related to long-context understanding, legal applications, medical applications, education, or software development. Participants rated which scheme, ability tags or conventional domains, better helped them identify benchmarks suited to each goal on a five-point Likert scale. 
As shown in Table~\ref{tab:userstudy-scenario}, the ability-tag scheme was preferred in four of the five scenarios, with 40 out of 50 responses favoring ability tags (mean $=4.02$, SD $=1.10$). The exception was the medical scenario, where the two schemes received comparable ratings (mean $=3.10$, $p=0.750$).
Participants also rated the ability-based taxonomy favorably for identifying and comparing benchmarks, with mean ratings of $4.40$ and $4.60$, respectively. These results reflect perceived usefulness and user preference. We did not directly measure benchmark selection accuracy or completion time. Per-item statistics and details of five scenarios are provided in Appendix~\ref{sec:appendix-userstudy}.

\section{Conclusion}\label{sec:conclusion}
We presented \textsc{BenchPress}, which characterizes benchmarks by the cognitive abilities they require rather than their surface domains, using a closed-loop pipeline that generates and refines ability tags without human ground-truth labels. 
Ability-tag similarity predicted inter-benchmark model-performance rankings markedly better than domain labels, and the scores of tag-similar neighbors provided an interpretive anchor for benchmarks not directly evaluated, outperforming domain-based and random selection.
\textsc{BenchPress} integrates ability selection, evaluation set construction, and reference-score-based interpretation into a single evaluation-planning workflow, so that benchmark selection starts from the evaluation objective rather than from post-hoc comparison.

\section*{Limitations}\label{sec:limitations}
Because \textsc{BenchPress} tagging takes only item text as input, it is, in principle, extensible to new benchmarks without historical model scores. However, incorporating such benchmarks into score-guided refinement requires securing an additional shared model-score matrix, which we leave as future work.
Furthermore, our evaluation covers only 19 benchmarks across three benchmark families, and generalization to other domains and evaluation tasks remains to be established. Moreover, while the core finding—that ability tags capture inter-benchmark relationships better than domain labels—was observed in our experiments, the benefit of closed-loop tag refinement at the benchmark level varied with the data composition. Finally, the target rank correlations depend on scores compiled from public leaderboards and technical reports; although we verified and corrected for differences in evaluation settings and versions, a dependence on the quality and missingness of public scores remains. The small sample size of our user study also limits the generalizability of the reported preferences.

\section*{Ethical Statement}\label{sec:ethicalstatement}
\textsc{BenchPress} uses only publicly available benchmark scores, descriptions, and metadata as input, and does not collect or process human subject data or personal information. The system aims to help plan which benchmarks to run under a limited evaluation budget; it does not replace full evaluation. Because a compact subset is, by definition, an approximation of the full evaluation, \textsc{BenchPress} may underestimate abilities that fall outside the target ability, such as safety, fairness, or robustness. We therefore recommend treating \textsc{BenchPress}'s recommendations only as an aid to evaluation planning in high-stakes deployment decisions, and separately checking for abilities the selected subset might miss. Public scores may also differ in provenance and evaluation configuration; the system therefore reports missing-score coverage alongside confidence to avoid over-interpreting the results.

\section*{Acknowledgments}
This work was supported by Korea Internet \& Security Agency(KISA) grant funded by the Korea government(PIPC) (No.RS-2026-25526342, Development of Technologies for Preventing Sensitive Information Inference and Risk Assessment in Foundation Model Operations). This work was supported by the National Research Foundation of Korea(NRF) grant funded by the Korea government(MSIT) (RS-2026-25483747). Additionally, this research was supported by Culture, Sports and Tourism R\&D Program through the Korea Creative Content Agency grant funded by the Ministry of Culture, Sports and Tourism in 2026 (Project Name: Develop AI agent technology to connect knowledge through public cultural facility-based discussion and communication, Project Number: RS-2026-25520645). This work was supported by the Institute of Information \& Communications Technology Planning \& Evaluation(IITP)-Innovative Human Resource Development for Local Intellectualization program grant funded by the Korea government(MSIT) (IITP-2026-RS-2022-00156360). Lastly, we gratefully acknowledge VESSL for providing GPU resources.
\bibliography{custom}

\appendix
\clearpage

\section{Benchmarks}
\label{sec:appendix-benchmarks}
Our evaluation uses 19 benchmarks, grouped into three families: math reasoning, coding, and knowledge/reasoning. We collect the score matrix from leaderboards and technical reports.
\begin{itemize}
    \item \textbf{Math reasoning}: AIME 2024\cite{aime24}, AIME 2025\cite{aime25}, HMMT Feb 2025\cite{Dekoninck2026BeyondBM}, GSM8K\cite{cobbe2021gsm8k}, MATH500\cite{hendrycks2021measuringmathematicalproblemsolving}
    \item \textbf{Coding}: HumanEval\cite{chen2021evaluating}, MBPP\cite{austin2021program}, LiveCodeBench\cite{jain2025livecodebench}, SciCode\cite{tian2024scicode}
    \item \textbf{Knowledge/Reasoning}: MMLU\cite{hendrycks2020measuring}, MMLU-Pro\cite{wang2024mmluprorobustchallengingmultitask}, MMLU-Redux\cite{gema2025we}, GPQA\cite{rein2023gpqagraduatelevelgoogleproofqa}, SuperGPQA\cite{du2026supergpqa}, HLE\cite{phan2025humanity}, SimpleQA\cite{wei2024measuring}, ARC Challenge\cite{clark2018think}, BBH\cite{suzgun2022challengingbigbenchtaskschainofthought}, Drop\cite{dua2019drop}
\end{itemize}
Evaluated-model coverage differs across benchmarks; when scores are missing, we compute $R$ only over the shared subset of models.

\section{Models}
\label{sec:appendix-models}
We compute the score-pattern similarity $R$ using 6 \emph{seen} models with relatively sufficient coverage across all benchmarks. The remaining 7 \emph{held} models are not used in selection; we use them only as a probe to check held-model generalization.
\begin{itemize}
    \item \textbf{Seen}: Claude-Sonnet-4\footnote{\url{https://www.anthropic.com/news/claude-4}}, DeepSeek-v3\cite{liu2024deepseek}, GPT-4o\cite{hurst2024gpt}, GPT-oss-20b\cite{agarwal2025gpt}, Gemma-3-4B\cite{gemmateam2025gemma3technicalreport}, Qwen2.5-72B\cite{qwen2.5}
    \item \textbf{Held}: Claude-3.5-Sonnet\footnote{\url{https://www.anthropic.com/news/claude-3-5-sonnet}}, GLM-4.7\cite{glm5team2026glm5vibecodingagentic}, GPT-oss-120b\cite{agarwal2025gpt}, KIMI-K2\cite{team2025kimi}, Llama-3.1-8B\cite{grattafiori2024llama}, Phi-4-Mini\cite{abouelenin2025phi}, Qwen3-235B\cite{yang2025qwen3}
\end{itemize}
In total, we use 13 models: seen models for computing $R$ and for subset selection, and held models only for verifying generalization.

\begin{table}[t]
    \centering
    \footnotesize
    \setlength{\tabcolsep}{4pt}
    \renewcommand{\arraystretch}{1.0}
    \begin{tabular}{@{}p{0.36\linewidth}p{0.60\linewidth}@{}}
        \hline
        \textbf{Tag} & \textbf{Definition (summary)} \\
        \hline
    Analogical Reasoning & Map an underlying relation between pairs or structures. \\
    Commonsense \& Causal Reasoning & Use everyday plausibility to infer causes, effects, or likely next events. \\
    Contextual Retrieval & Locate and extract explicit information within the prompt. \\
    External Knowledge Retrieval & Access facts, terminology, or data not provided in the prompt. \\
    Formal Deduction & Derive logically entailed conclusions from explicit premises or rules. \\
    Pattern Induction & Infer underlying rules or trends from examples to generalize. \\
    Numerical Computation & Perform arithmetic, algebraic, or statistical calculations. \\
    Spatial \& Geometrical Reasoning & Reason about layouts, shapes, positions, directions, distances, or geometry. \\
    Temporal Reasoning & Reason about ordering, simultaneity, duration, dates, or time markers. \\
    Procedural Planning & Decompose a complex goal into ordered steps or sub-tasks. \\
    Constraint Satisfaction & Identify and follow explicit restrictions, boundary conditions, or format requirements. \\
        \hline
    \end{tabular}
    \caption{Representative learned ability tag vocabulary. Each tag is reused across multiple benchmarks rather than tied to a single benchmark family.}
    \label{tab:appendix-tags}
\end{table}
\section{Tagger Calibration}
\label{sec:appendix-tagger}
We select the tagger model by measuring each candidate small model's fidelity and per-item cost against the tags of large teacher models. Fidelity is measured as the cosine similarity of benchmark profiles (worst benchmark relative to the teacher), and per-item cost is computed from actual gateway pricing. We uniformly sampled 100 items per benchmark from 8 benchmarks and tagged them with each teacher and candidate.

\begin{figure}[t]
    \centering
    \includegraphics[width=\linewidth]{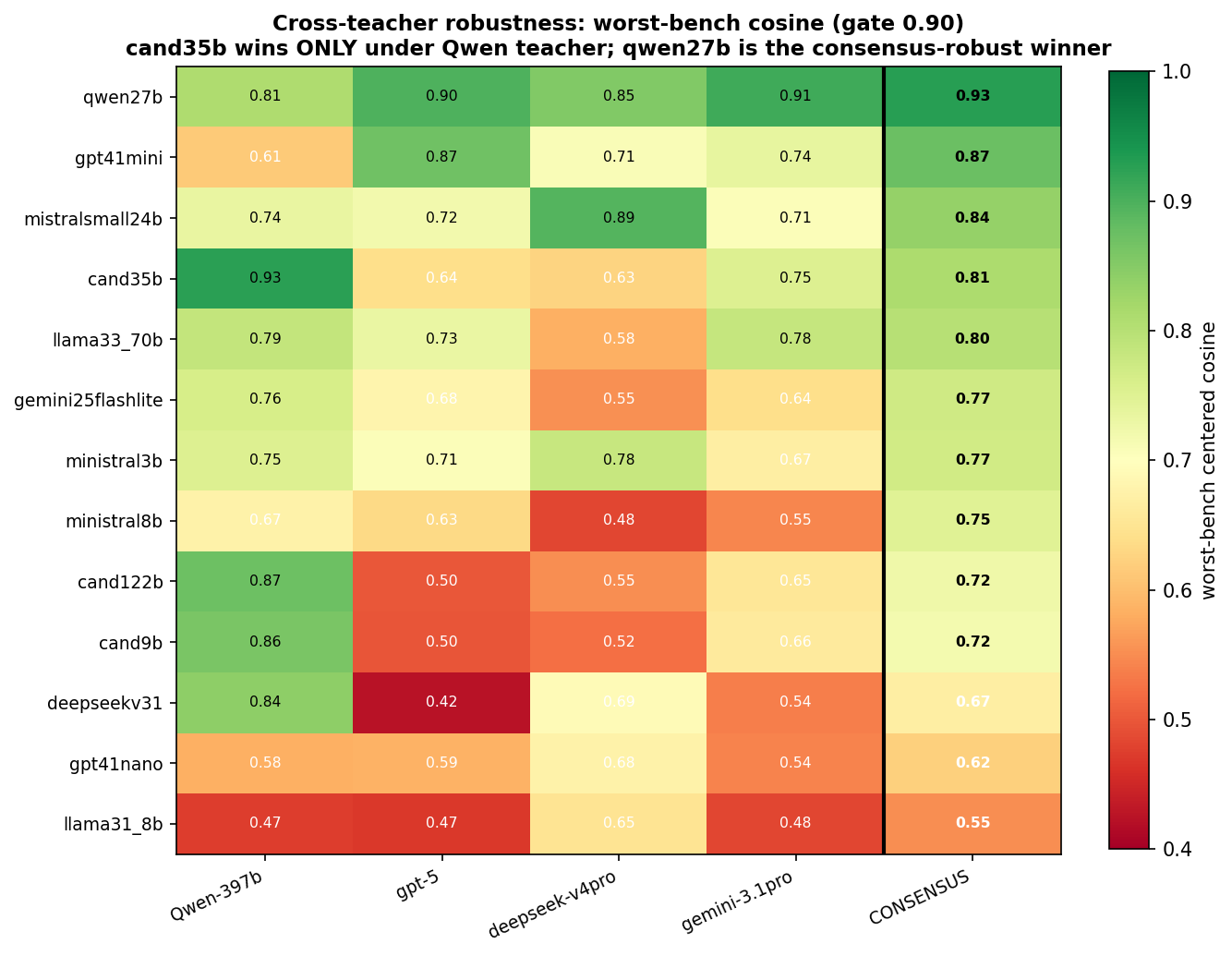}
    \caption{Cross-teacher fidelity of candidate taggers. Each candidate's worst-benchmark cosine to each of four teachers (different model families). A candidate matching only the Qwen teacher (e.g.\ cand35b) is a family-mimicry artifact; Qwen3.5-27B is the only candidate with uniformly high fidelity across all teachers (consensus winner).}
    \label{fig:cross-teacher}
\end{figure}

A single-teacher reference favors candidates from the same family, which mimics the teacher's judgment tendencies. Indeed, under a single Qwen teacher, the same-family candidate cand35b showed the highest fidelity; under a consensus criterion over four teachers from different families (Qwen3.5-397B, GPT, DeepSeek, Gemini), however, this candidate dropped sharply on non-Qwen teachers (worst-teacher cosine $0.79$) and was eliminated. In contrast, Qwen3.5-27B showed uniformly high fidelity across all four teachers (worst-teacher cosine $0.877$, consensus $0.914$) and was the only candidate to pass the gate ($0.80$) (Figure~\ref{fig:cross-teacher}). In a confirmation test with bootstrap resampling over items, its worst-teacher fidelity had a 95\% confidence interval of $[0.819, 0.890]$, above the gate (pass rate $0.99$), confirming that the selection is not an artifact of the particular item sample. We run the tagger with reasoning disabled, which greatly reduces output tokens per call, achieving roughly $26\times$ cost efficiency relative to the teacher.

\section{Tag Refinement and Generalization}
\label{sec:appendix-refine}
We validate the generalization of the tag refinement discussed in \S\ref{sec:4.2} at two levels. Refinement is performed with the Autotagging Loop (\S\ref{sec:3.2}); the acceptance gate admits only improvements whose pass rate in a bootstrap-over-items test meets the threshold ($0.9$).

\paragraph{Item-level generalization}
We re-tag a fresh item sample, disjoint from the items used for refinement, with both the seed and the refined tags, and compare alignment scores. The refined tags improved over the seed by $0.11$, and this improvement was confirmed with a pass rate of $1.00$ in the bootstrap-over-items test.

\begin{figure}[t]
    \centering
    \includegraphics[width=\linewidth]{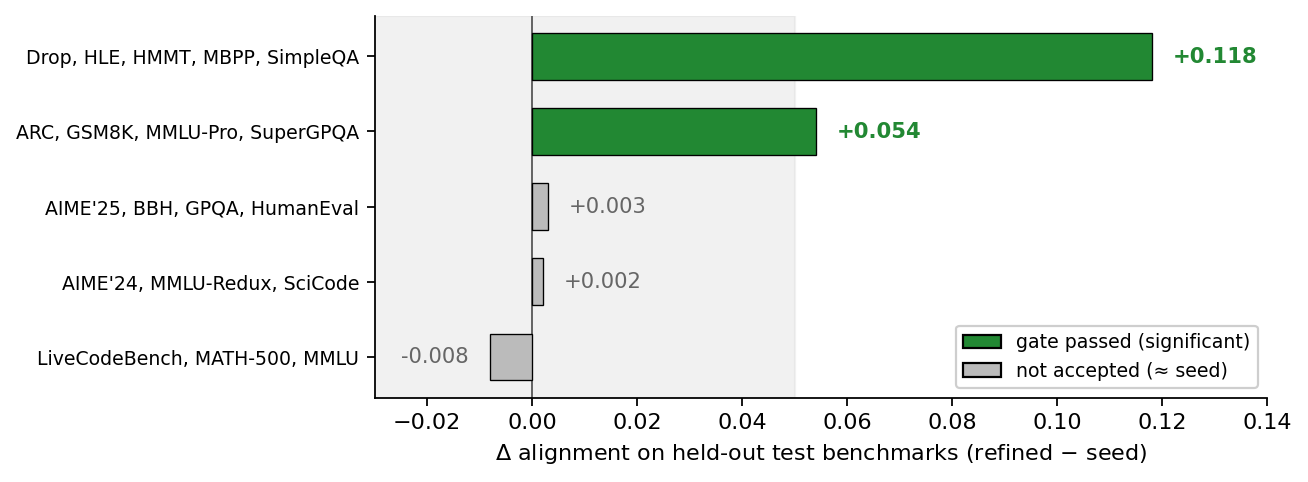}
    \caption{Held-out generalization (5-fold CV). Each bar is the alignment-score change (refined $-$ seed) on a fold's held-out benchmarks. When the gate accepts a significant gain (green), it transfers to unseen benchmarks (up to $0.12$); otherwise (gray) refined tags stay within the shaded decode-noise floor, i.e.\ no degradation was observed in these evaluated folds.}
    \label{fig:foldsweep}
\end{figure}

\paragraph{Benchmark-level generalization}
We split the benchmarks into family-stratified 5 folds and, in each fold, compare alignment scores before and after refinement only on the held-out benchmarks not used for refinement (Figure~\ref{fig:foldsweep}). In folds where the acceptance gate admitted an improvement, gains of up to $0.12$ were transferred to the held-out benchmarks; in folds where no improvement was admitted, the alignment score remained identical to the seed within the decode-noise level, confirming that no degradation was observed in these evaluated folds.

\begin{figure}[t]
    \centering
    \includegraphics[width=\linewidth]{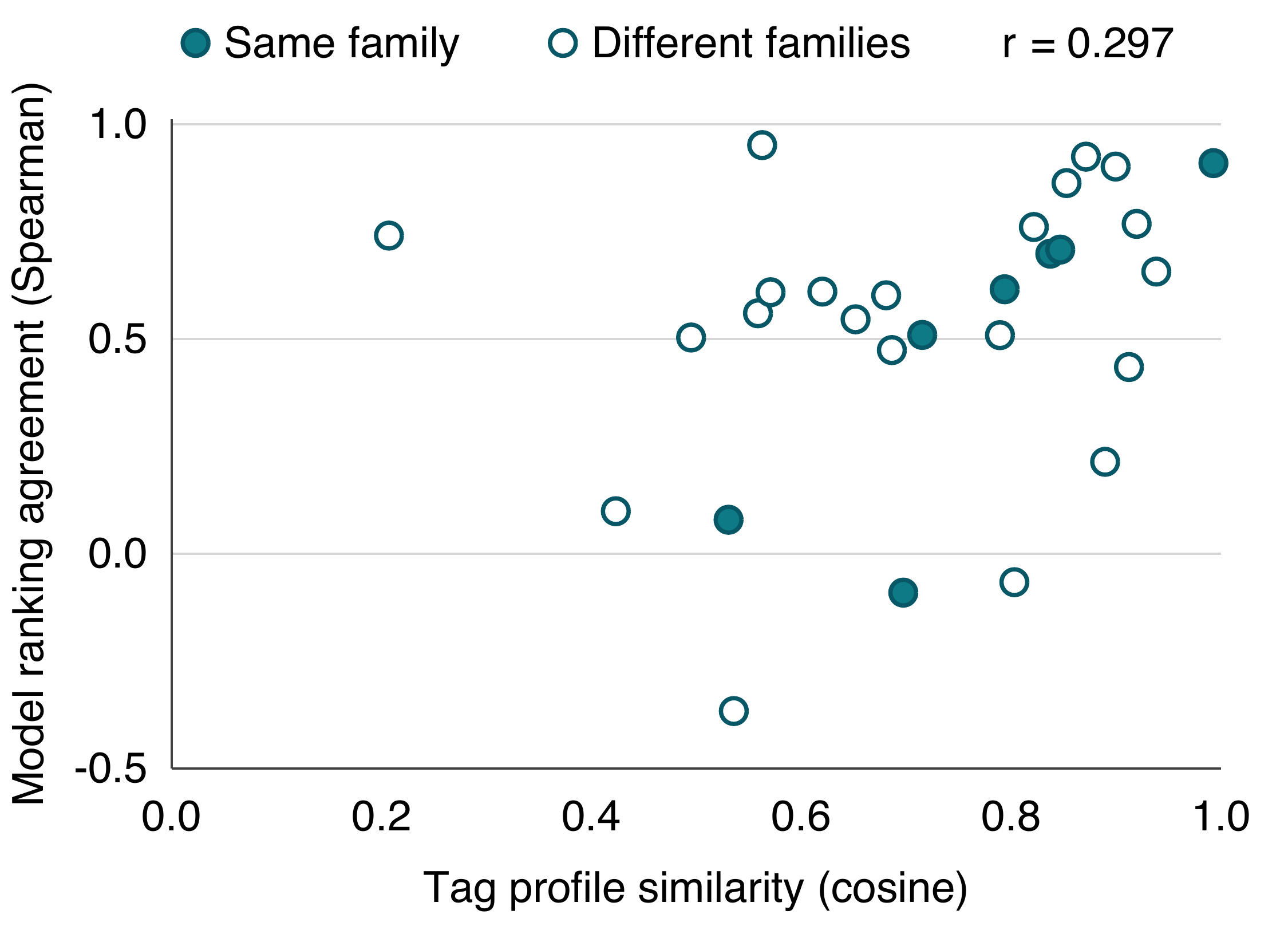}
    \caption{Tag-profile similarity and model-ranking agreement across 28 benchmark pairs in which both benchmarks were held out during refinement
    (Pearson $r=0.297$).}
    \label{fig:heldout-tag-validity}
\end{figure}

We additionally examine the relationship between tag similarity and model-ranking agreement using only pairs in which both benchmarks were held out during refinement. Across the five folds, this yields 28 benchmark pairs, with a Pearson correlation of 0.297 (Figure~\ref{fig:heldout-tag-validity}).

\paragraph{Automatic expansion of abilities}
During refinement, the improver introduced abilities on its own that were absent from the seed tag set (e.g., algorithmic procedure execution). Given that the seed vocabulary contained no axis for querying coding-related abilities, this effectively expands the range of abilities users can query.

\section{User Study: Detailed Results}\label{sec:appendix-userstudy}
Ten participants experienced in benchmark selection took part in the study (six graduate students, two researchers, one undergraduate, and one industry practitioner). Before using BenchPress, participants completed a questionnaire assessing their prior benchmark selection experiences. They then freely explored the website without prior instructions or explanations of its features or cognitive ability tagging scheme. Afterward, participants evaluated the clarity, usefulness, and coverage of the cognitive ability tags. Both pre- and post-use questionnaire items were rated on a five-point Likert scale (1: strongly disagree, 5: strongly agree). We report per-item statistics below (Table~\ref{tab:userstudy-items}).

Subsequently, to compare domain-based classification with cognitive ability tags, we presented five hypothetical benchmark selection scenarios: (i) \textit{General}, focusing on long-document comprehension without specifying a domain; (ii) \textit{Legal}, requiring contextual understanding, logical reasoning across clauses, and summarization; (iii) \textit{Medical}, requiring medical knowledge recall, symptom-based reasoning, and judgment under uncertainty; (iv) \textit{Education}, requiring concept explanation, error diagnosis, and step-by-step problem solving; and (v) \textit{Software Development}, requiring code generation, code comprehension and debugging, and cross-file reasoning. For each scenario, participants rated the relative usefulness of the two classification approaches for identifying suitable benchmarks on a five-point scale (1: domain-based classification much more useful, 5: cognitive ability tags much more useful). 

\begin{table}[h]
\centering
\footnotesize
\setlength{\tabcolsep}{4pt}
\renewcommand{\arraystretch}{1.0}
\begin{tabular}{@{}lcc@{}}
\hline
\textbf{Item} & \textbf{Mean} & \textbf{SD} \\
\hline
\multicolumn{3}{@{}l}{\textit{Domain-based scheme (pre-use)}} \\
Time cost in finding a benchmark        & 3.80 & 0.63 \\
Difficulty comparing benchmarks         & 4.50 & 0.53 \\
Ease of inferring evaluated ability     & 3.00 & 0.94 \\
Sufficiency of information for purpose   & 2.70 & 0.95 \\
Same-domain benchmarks differ in ability & 3.90 & 0.99 \\
\hline
\multicolumn{3}{@{}l}{\textit{Ability taxonomy (post-use)}} \\
Clarity of tag semantics                & 4.30 & 0.48 \\
Difficulty assigning a benchmark to a tag & 2.40 & 0.97 \\
Adequacy for understanding evaluation   & 4.50 & 0.53 \\
Adequacy for identifying benchmarks     & 4.40 & 0.70 \\
Adequacy for comparing benchmarks       & 4.60 & 0.52 \\
Coverage of relevant abilities          & 4.10 & 0.32 \\
\hline
\end{tabular}
\caption{Per-item ratings for the domain-based scheme (pre-use) and the
ability taxonomy (post-use). $\dagger$ denotes a reverse-worded item
(lower is better).}
\label{tab:userstudy-items}
\end{table}
\end{document}